\pdfoutput=1

\documentclass[10pt,twocolumn,letterpaper]{article}

\usepackage[pagenumbers]{cvpr} %

\usepackage{tabularx,array}
\usepackage{tikz}
\usetikzlibrary{arrows.meta}
\newcommand{\framework}{ArtiLogic\xspace}
\newcommand{\benchmarkname}{TINKER\xspace}
\newcommand{\bdl}{BDL\xspace}
\newcommand{\na}{\textemdash}

\usepackage{pifont}
\newcommand{\cmark}{\ding{51}}
\newcommand{\xmark}{\textcolor{black!45}{\ding{55}}}
\DeclareRobustCommand{\pmark}{\tikz[baseline=-0.6ex]{\draw (0,0) circle (0.55ex); \fill (0,0.55ex) arc (90:270:0.55ex) -- cycle;}}

\newcolumntype{Y}{>{\raggedright\arraybackslash}X}


\definecolor{cvprblue}{rgb}{0.21,0.49,0.74}
\usepackage[pagebackref,breaklinks,colorlinks,allcolors=cvprblue]{hyperref}

\def\confName{CVPR}
\def\confYear{2027}

\title{ArtiLogic: Manual-Grounded Generation of 3D Appliances with Physically Executable Logic}

\author{%
Jinze Wu$^{1}$\quad
Yurun Chen$^{2,3}$\quad
Minchao Jiang$^{2,3}$\quad
Xun Zhang$^{2}$\quad
Chengtai Li$^{4}$\quad
Wentao Zhu$^{2,\dagger}$\\[4pt]
$^{1}$ShanghaiTech University\quad
$^{2}$Eastern Institute of Technology, Ningbo\\
$^{3}$Shanghai Jiao Tong University\quad
$^{4}$The University of Nottingham Ningbo China\\[2pt]
\url{https://jz-wu.github.io/artilogic/}
}

\begin{document}
\twocolumn[{%
\renewcommand\twocolumn[1][]{#1}%
\maketitle
\vspace{-3mm}
\begin{center}
\captionsetup{type=figure}
\includegraphics[width=\textwidth]{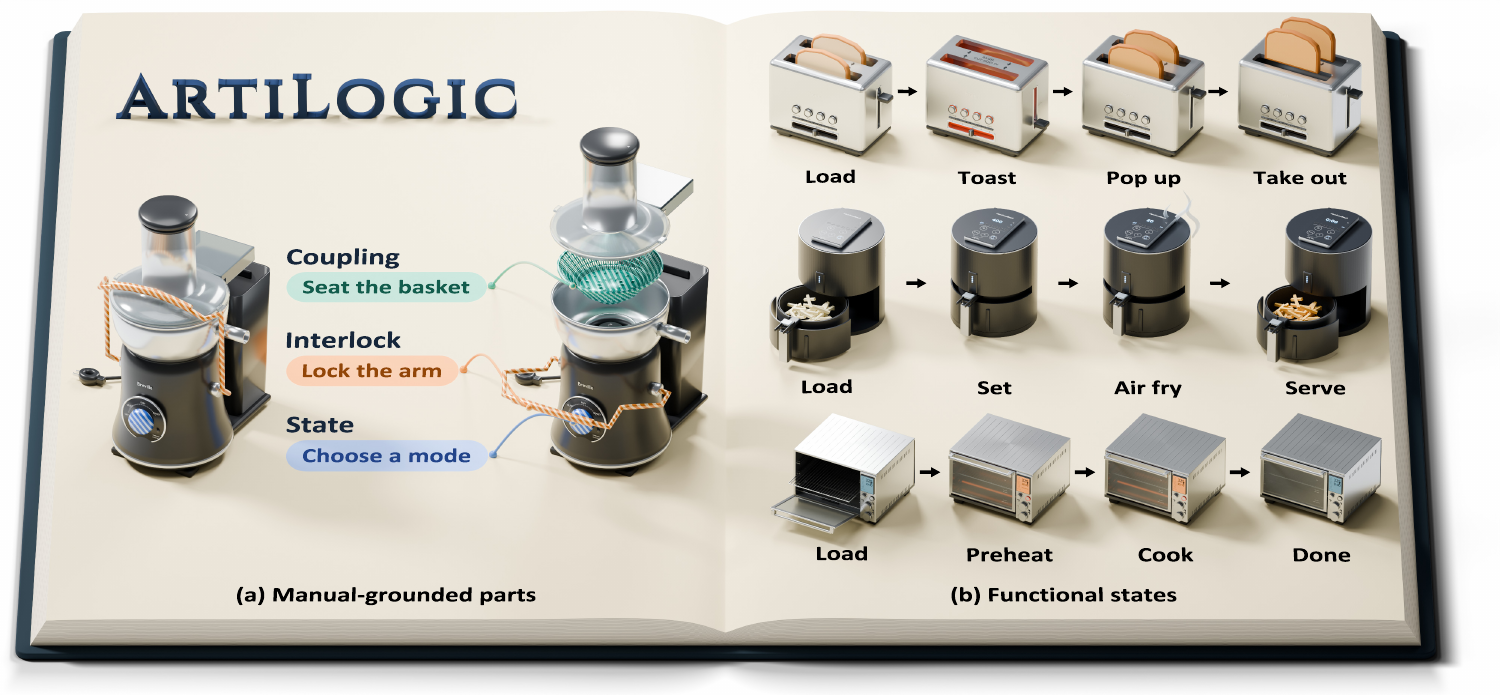}

\captionof{figure}{\textbf{Functional assets automatically generated by \framework from user manuals and product images.} (a)~Manual instructions specify assembly requirements, operating modes, and operational constraints. (b)~Executable device logic determines how the generated assets respond to user actions and transition between operating states.}
\label{fig:teaser}
\end{center}
\vspace{2mm}
}]
{\renewcommand{\thefootnote}{}\begin{NoHyper}\footnotetext{$^{\dagger}$Corresponding author.}\end{NoHyper}}
\raggedbottom
\begin{abstract}
Existing 3D generation methods model geometry, articulation, and physical properties to provide interactive assets for training and evaluating embodied agents in simulation. However, correctly executing device functions also requires control logic that specifies operating modes and dependencies on assembly states. Such logic is typically programmed manually for each device, making functional assets costly to generate at scale. To address this problem, we present \framework, which automatically generates 3D appliance assets with executable control logic from user manuals and product images. Each asset includes movable parts, detachable accessories, and a control program written in the Behavior Description Language (\bdl). \bdl reads part states and issues actuator commands, while the physics simulator computes the resulting part motion. \framework uses a multi-agent construction process in which agents collaborate on requirement extraction, asset construction, and verification feedback. We generate a dataset of 200 assets covering 33 types of household devices, with a substantially higher executable function rate than the baseline methods. Using these assets, we also construct \benchmarkname, an embodied benchmark that evaluates agents' ability to predict device behavior and execute tasks. This evaluation demonstrates the value of generated assets for analyzing the gap between prediction and execution in embodied agents.
\end{abstract}

\section{Introduction}\label{sec:introduction}
Training and evaluating embodied agents involves interacting with objects in simulation, which requires 3D assets with movable parts and physical properties~\cite{kolve2017ai2thor,li2024behavior1k,nasiriany2024robocasa,szot2021habitat}. Articulated-object datasets and asset collections provide such assets through part segmentation and joint annotations~\cite{xiang2020sapien,zhou2026articraft}. To reduce the cost of modeling each asset by hand, existing methods automatically generate articulated objects from images or text and check their geometry and motion~\cite{le2025articulate,li2025urdfanything,zhou2026articraft}. However, enabling generated assets to perform the appliance functions specified in their manuals also requires control logic for operating modes and dependencies on assembly states. For example, a washing machine can start a wash cycle only when its door is closed, after which it must lock the door and drive the drum according to its program. Generating such functional assets requires constructing the parts, assembly relations, and control programs together.

RealAppliance builds such assets by manually modeling each appliance and programming its controller~\cite{gao2025realappliance}. Each new device requires the same manual work. Automating this process poses two challenges. First, geometry, assembly connections, and control rules must jointly implement the functions specified in the manual. These elements constrain one another: the program must read the actual assembly state of the parts, and control commands must produce the intended motion through the generated connections. Second, functional correctness must be verified in the different states reached over a complete operation sequence. Attaching accessories, manipulating controls, or switching operating stages changes the physical and logical conditions under which a function is executed. Errors may emerge only in certain combinations of these states, so verification must examine the configurations reached during operation.

To this end, we present \framework, a multi-agent framework that automatically generates functional assets from user manuals and product images. Independent agents extract functional requirements and devise tests from the manual. A builder agent constructs the geometry and assembly relations together with the device program. It writes the program in the Behavior Description Language (\bdl). \bdl reads actual part states and controls motion only through actuator commands, with the resulting part motion computed by the physics simulator. Following the operation sequences in the tests, the system checks control logic, assembly connections, and physical effects in the corresponding device states. Measurements from failed steps are returned to the builder agent to guide asset repairs. We use \framework to build 200 functional assets spanning 33 types of household devices. Comparisons on RealAppliance devices show that \framework substantially improves the executable function rate of generated assets.

Building on these functional assets, we further introduce \benchmarkname, an embodied benchmark that pairs predictions of device behavior with manipulation tasks that depend on the same device rules. Prediction evaluates whether agents can anticipate the consequences of an action, while execution requires them to complete the corresponding task in simulation. Executions are scored using their full traces to check the sequence of required stages, action constraints, and physical effects. In our experiments, agents sometimes predicted device behavior correctly and still failed the corresponding task. Final-state checks also missed errors that full-trace scoring detected.

In summary, our contributions are as follows:
\begin{itemize}
\item We present \framework, a framework that automatically generates functional 3D appliances from user manuals and product images. It jointly constructs geometry, assembly connections, and control programs, using functional tests to guide repairs during generation.
\item We introduce a functional asset representation that connects device control logic to physical parts. The control program reads actual part states and controls motion only through actuator commands. The physics simulator computes the resulting motion from the asset's structure and assembly state.
\item We build a dataset of 200 validated functional assets and demonstrate their value for embodied evaluation through downstream experiments.
\end{itemize}

\section{Related Work}\label{sec:related}
\begin{table*}[t]
\centering\footnotesize
\caption{\textbf{Comparison with related work.} The physical dynamics column indicates whether a method simulates masses and forces in addition to geometry and collisions. The symbols denote full support (\cmark), partial support (\pmark), absence (\xmark), and inapplicability (\na).}
\label{tab:positioning}
\setlength{\tabcolsep}{5pt}
\begin{tabular}{@{}ll*{6}{c}@{}}
\toprule
& & Separable & Physical & Device & Automatic asset & From & Tasks needing \\
Work & Type & assembly & dynamics & logic & construction & manuals & device logic \\
\midrule
PartNet-Mobility~\cite{xiang2020sapien} & Dataset & \xmark & \cmark & \xmark & \xmark & \xmark & \xmark \\
BEHAVIOR-1K~\cite{li2024behavior1k} & Simulator & \pmark & \cmark & \pmark & \xmark & \xmark & \pmark \\
ArtVIP~\cite{jin2026artvip} & Digital twins & \xmark & \cmark & \pmark & \xmark & \xmark & \xmark \\
\midrule
Artisan~\cite{cai2026artisan} & Generation & \xmark & \cmark & \xmark & \cmark & \xmark & \xmark \\
\midrule
RealAppliance~\cite{gao2025realappliance} & Assets + benchmark & \xmark & \cmark & \cmark & \xmark & \cmark & \cmark \\
CheckManual~\cite{long2025checkmanual} & Benchmark & \xmark & \cmark & \xmark & \xmark & \cmark & \xmark \\
\midrule
VGEBench~\cite{zheng2026vgebench} & Benchmark & \xmark & \xmark & \cmark & \xmark & \xmark & \cmark \\
ApBot~\cite{zhang2025apbot} & Logic model & \na & \xmark & \cmark & \na & \cmark & \cmark \\
\midrule
\textbf{\framework (ours)} & Generation + benchmark & \cmark & \cmark & \cmark & \cmark & \cmark & \cmark \\
\bottomrule
\end{tabular}
\end{table*}

\paragraph{Articulated assets.}
An articulated object is commonly modeled as rigid parts connected by joints. PartNet annotates fine-grained parts on tens of thousands of shapes~\cite{mo2019partnet}, and PartNet-Mobility provides more than two thousand objects with annotated joints~\cite{xiang2020sapien}. These assets provide supervision for models that infer or generate parts and joints. They also serve as interactive objects in simulation environments used to train and evaluate embodied agents~\cite{kolve2017ai2thor,szot2021habitat,li2021igibson2,gu2023maniskill2,li2024behavior1k,nasiriany2024robocasa}. Recent datasets use cross-category labels to describe the roles of operable parts~\cite{geng2023gapartnet}. Other datasets document properties such as absolute scale, materials, and affordances and describe object functions in text~\cite{cao2025physx}. Some datasets provide realistic digital twins with simple built-in interactions, such as a switch that turns on a light~\cite{jin2026artvip}. These datasets describe object structure and motion, with support for device behavior limited to simple triggers. The assets generated by \framework add this missing layer: the logic of a device and its physical link to the parts.

\paragraph{Appliance function and logic.}
Household appliances have some of the richest hidden states among everyday objects, which is why we build our assets for them. RealAppliance builds 100 appliances by hand and aligns their mechanisms and controllers with their manuals. It uses these assets to evaluate manual retrieval, part grounding, and manipulation planning~\cite{gao2025realappliance}. MAGE synthesizes training data for these planning tasks from per-part state graphs and hand-written plan templates~\cite{long2026mage}. CheckManual studies manipulation that follows a manual on articulated models in simulation~\cite{long2025checkmanual}, where each part only needs to be brought to a target state and the appliance has no logic of its own. ApBot uses manuals to build symbolic models of appliance states and actions~\cite{zhang2025apbot}. VGEBench runs state machines over annotated views of existing devices~\cite{zheng2026vgebench}. EgoFun3D attaches function templates to objects reconstructed from egocentric video~\cite{peng2026egofun3d}. In these studies, device logic is typically written by hand or modeled separately from the physical asset. This leaves open whether the asset's geometry and physics can produce the specified behavior during operation. \framework joins device logic with physical operation in a single asset, which provides the basis for \benchmarkname, a benchmark whose tasks require both.

\paragraph{Generating articulated assets.}
Because building assets by hand does not scale, a large body of work produces articulated objects automatically. Reconstruction methods recover parts and joints from observations of an object in different articulation states~\cite{jiang2022ditto,liu2023paris}, and generative models learn priors over articulated shapes~\cite{lei2023nap,liu2024cage,liu2025singapo}. Vision--language pipelines predict simulation descriptions or write programs that compose parts and joints~\cite{chen2024urdformer,li2025urdfanything,mandi2025real2code,le2025articulate}. Agentic generators combine validity with scale: the agent writes the asset as code, executes it, and revises it from the feedback~\cite{shinn2023reflexion,chen2024selfdebug,hu2024scenecraft,lu2025ll3m,alrashedy2025cadcodeverify}. Articraft generates more than ten thousand objects in this way~\cite{zhou2026articraft}, and Artisan adds an independent reviewer and physics simulation feedback to make the assets physically grounded~\cite{cai2026artisan}. These generators produce kinematic assets and check their structure, motion, and physical plausibility. Whether the assets produce the expected outcomes when operated according to their manuals remains untested. \framework is, to our knowledge, the first to generate assets that carry device logic: the logic acts on the asset only through its physical parts, and each function is verified in the states that the device reaches during use. \cref{tab:positioning} compares representative works discussed above.
\section{Functional Asset Representation}\label{sec:representation}

\subsection{Structure and State Machine}\label{sec:structure}
An articulated asset consists of parts $\mathcal{P}$ and joints $\mathcal{J}$ that let them move. A functional asset $\mathcal{A}=(\mathcal{P},\mathcal{J},\mathcal{R},\mathcal{I},\delta)$ also includes assembly relations $\mathcal{R}$, functional interfaces $\mathcal{I}$, and device logic $\delta$. An assembly relation links two parts that can be separated and reattached, such as a tank and its base. It records whether the parts are currently joined. The device logic uses this information to check whether the accessory is in place and can lock it once attached.

We model the logic as a state machine whose state $s$ combines discrete variables, such as the operating stage or whether a lock is engaged, with continuous quantities and running timers~\cite{harel1987statecharts,henzinger1996hybrid}. The state machine and the physical asset interact in a closed loop. Let $x_t$ denote the asset's physical state, given by the poses and velocities of its parts. Let $a_t$ denote the user's action. The input $e_t$ represents operating conditions described separately from the geometry, such as power, load, and temperature. Then
\begin{equation}\label{eq:loop}
\begin{aligned}
o_t &= \big(h(x_t),\, e_t\big) &&\text{(sensing)}\\
(s_{t+1},\, u_t) &= \delta(s_t,\, o_t) &&\text{(logic)}\\
x_{t+1} &= f(x_t,\, u_t,\, a_t) &&\text{(physics)}
\end{aligned}
\end{equation}
where $h$ reads the functional interfaces, $u_t$ collects the commands that the logic issues, and $f$ is the physics simulation. Physical events drive the state through $h$, and the state acts back on the object through $u_t$: in a washer, pressing start with the door closed begins the cycle and locks the door, and the drum turns only while the program runs. We model and verify how physical actions change the device state and how the resulting state constrains what the user can do next.

\subsection{Physically Grounded Behavior}\label{sec:contract}
Determining whether an asset realizes a device function requires checking both program behavior and physical outcomes. At every step of an operation sequence prescribed by the manual, the device state and commands must satisfy the requirements, and the corresponding physical effects must occur. A rotating drive does not imply that a disengaged attachment also rotates.

Device logic reads actual part states through functional interfaces. It can issue only predefined actuator and display commands. The physics simulator determines how the parts move and which poses they reach. Checks can therefore separately assess whether the device issues the correct commands and whether the generated mechanism produces the intended effects.

\subsection{BDL}\label{sec:bdl}
\begin{figure}[htbp]
\centering
\includegraphics[width=\linewidth]{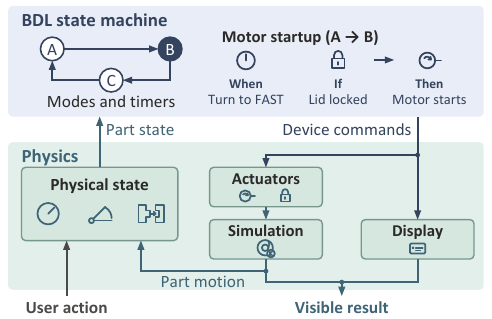}
\caption{\textbf{BDL and physical execution.} BDL reads part states and issues device commands, while physics simulation determines the resulting motion.}
\label{fig:bdl_state_machine}
\end{figure}

The Behavior Description Language (\bdl) expresses device logic as states and transition rules. A program declares discrete states, continuous variables, and timers, and each rule specifies a triggering event, a condition, and an effect. Rules refer to the asset through functional roles, while bindings identify the corresponding physical components. Functional roles are bound to joints or touch surfaces, and assembly relations to pairs of parts. Changing these bindings allows the same device logic to be reused across instances of the same device type.

The compiler checks references and bindings. The compiled program runs at a fixed logic timestep alongside the physics simulation and follows the same restrictions on sensing and control interfaces. Prohibitions in the manual can be declared as invariants~\cite{baier2008principles} for an independent checker to verify. The checker can also inspect the states and transition rules of different devices. Executing the program along an operation sequence yields the reference state trajectory used to score \benchmarkname tasks.

\section{\framework}\label{sec:method}
\begin{figure*}[t]
\centering
\includegraphics[width=\textwidth]{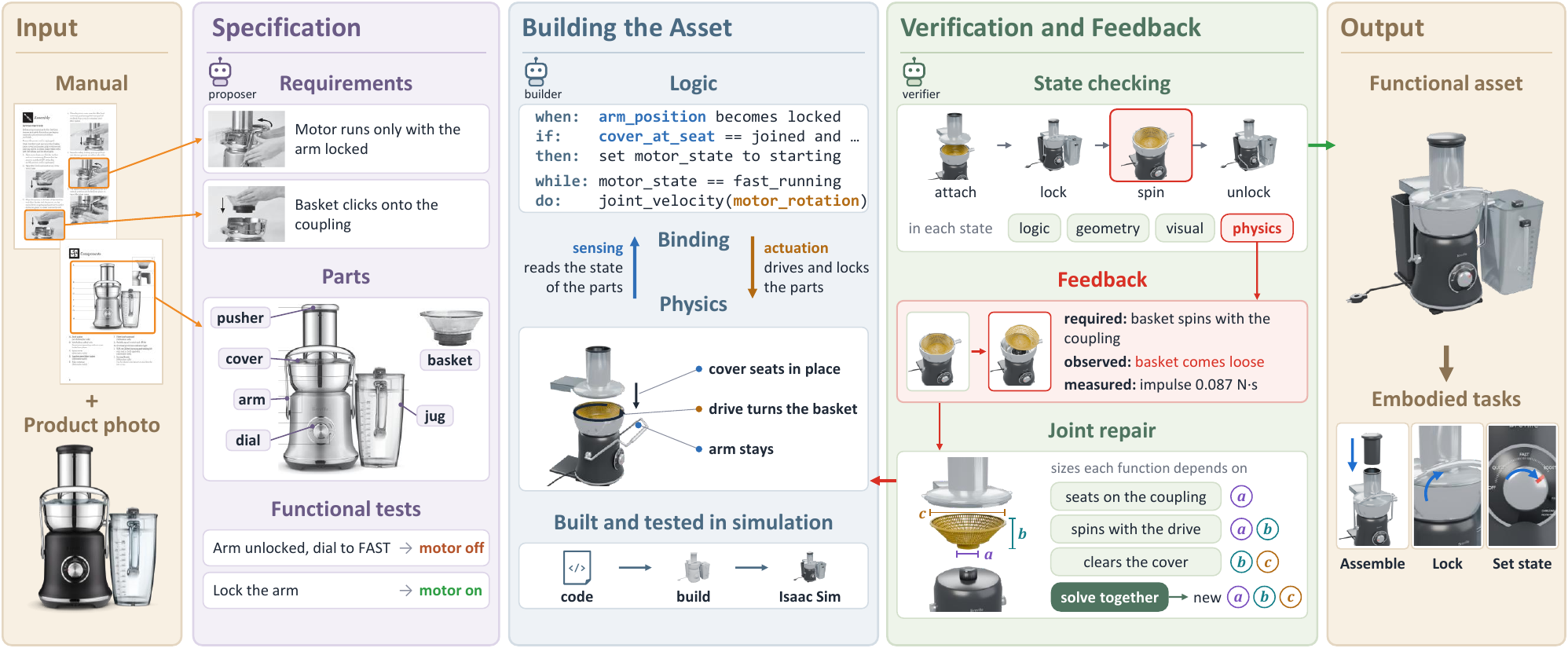}
\caption{\textbf{Overview of \framework.} From a user manual and product images, \framework derives functional requirements and tests, builds a functional asset, and checks its behavior and physical structure in the states reached during function execution.}
\label{fig:pipeline}
\end{figure*}

Given the manual and product images of a device, \framework builds a functional asset in three steps (\cref{fig:pipeline}). It first fixes what the device must do from the manual (\cref{sec:spec}). A builder agent then writes the asset as code, including its logic and the interfaces that bind the logic to physics (\cref{sec:build}). Finally, every function is verified in the states that the device reaches during use, and failed checks return to the builder until the whole device passes (\cref{sec:in_use}).

\subsection{Specification from the Manual}\label{sec:spec}
During asset construction, the agent uses the results of independent checks to guide repairs. We use user manuals as the basis for these checks because they specify the required parts, supported functions, and the conditions and procedures for performing those functions. \framework derives construction inputs and functional tests from this information.

A proposer model, independent of the builder, extracts functional requirements and necessary parts, documenting how each part is operated and its role in performing device functions. Each requirement cites its source in the manual. A reviewer model checks for omissions and contradictions, and the revised information is supplied to the builder as input. Before generation, \framework finalizes the requirements for the asset's parts, functions, and operating procedures.

The same proposer model generates functional tests from the manual and stores them separately from the construction inputs. Each test specifies an operation sequence and the expected responses. The test suite must cover the extracted functional requirements and operating rules, and check the behavior of the relevant parts to verify that the asset implements the specified functions. \framework freezes the functional tests before construction and keeps their full contents hidden from the builder. During construction, the checker runs these tests and reports failing steps and discrepancies between expected and actual results to the builder.

\subsection{Building the Asset}\label{sec:build}
Inspired by Articraft~\cite{zhou2026articraft}, \framework uses a coding agent to jointly construct an asset's control program and physical structure. Functional requirements constrain both how the device responds to user actions and how its parts assemble and move. The builder translates operating conditions and device responses into \bdl rules and uses part information and product images to generate geometry and assembly structures. The builder declares what each physical interface must do. It uses standard components from the physical interface SDK to build the corresponding mechanisms. These components encode the physical rules for generating the corresponding structures and parameters.

Bindings connect the program to these structures, specifying which parts supply state readings to \bdl and which actuators receive control commands. The program interprets part states using the same interface definitions used for mechanical construction. Because device functions require physical connections and actuation, we integrate the asset into Isaac Sim~\cite{isaacsim} during generation, providing instantiated physical objects for program sensing and control. \bdl reads the actual simulated part states and acts on the asset through the generated interfaces. The simulator computes the resulting motion from the asset's structure and physical parameters.

\begin{table*}[!tp]
\centering\small
\setlength{\tabcolsep}{2.2pt}
\caption{\textbf{Main results} on 25 RealAppliance devices. Rates are percentages averaged over applicable devices. A dash indicates that the metric is outside the scope of a method.}
\label{tab:asset_function_results}
\begin{tabular*}{\textwidth}{@{\extracolsep{\fill}}l*{7}{c}@{}}
\toprule
 & \multicolumn{3}{c}{Function} & \multicolumn{2}{c}{Interfaces} & \multicolumn{2}{c}{Physics} \\
\cmidrule(lr){2-4}\cmidrule(lr){5-6}\cmidrule(l){7-8}
Method & \shortstack{Logic\\pass $\uparrow$} & EFR $\uparrow$ & \shortstack{Pair\\corr. $\uparrow$} & Coverage $\uparrow$ & ISR $\uparrow$ & Hold $\uparrow$ & Collision $\downarrow$ \\
\midrule
Articulate-Anything~\cite{le2025articulate} & -- & -- & -- & 15.6 & 6.1 & 12.0 & 11.8 \\
Articraft~\cite{zhou2026articraft} & -- & -- & -- & 70.4 & 28.5 & 26.0 & 7.1 \\
Artisan~\cite{cai2026artisan} & -- & -- & -- & 61.3 & 28.8 & 42.8 & 4.3 \\
Coding agent (GPT-6 Astra) & 47.9 & 49.9 & 47.2 & 91.2 & 68.9 & 81.0 & 8.9 \\
Coding agent (GPT-6.1 Sol) & 51.4 & 52.9 & 46.5 & 88.7 & 68.9 & 79.4 & 10.1 \\
\midrule
Ours (GPT-6 Astra) & \textbf{84.2} & \textbf{81.5} & \textbf{81.6} & \textbf{95.1} & \textbf{85.9} & \textbf{93.3} & \textbf{1.2} \\
Ours (GPT-6.1 Sol) & 76.6 & 76.0 & 72.8 & 94.2 & 83.4 & 90.1 & 3.3 \\
\bottomrule
\end{tabular*}
\end{table*}

\subsection{Verification During Use}\label{sec:in_use}
\framework determines the device states to be checked from the operation sequences in the functional tests. Each test is first executed on the \bdl program to check the expected states and outputs at each step and record the whole-device state and control commands. Operating constraints from the manual are checked as invariants. The system then reproduces the states reached by the tests on the physical asset, preserving the assembly relations and control conditions established by preceding operations for geometric and physical checks.

At each state, geometric checks examine how parts move and whether they collide. Physical checks assess whether assembled parts stay in place and actuation produces the intended effects. An independent vision model~\cite{wu2024gpt4v} compares the rendered results with expected visible outputs. When a check fails, the system reports the failing step, expected and actual results, and relevant measurements to the builder. The builder uses this feedback to identify the geometry, assembly, or program elements that require modification.

When multiple functions depend on shared dimensions, the builder uses the measurements to express each function's dimensional requirements as linear constraints and jointly solves for the smallest change to the original design:
\begin{equation}\label{eq:repair}
\begin{aligned}
\theta^\star &= \arg\min_{\theta\in\Theta}\|\theta-\theta^0\|,\\
\text{s.t.}\quad &w_k^\top\theta\le b_k-m,\qquad k\in\mathcal{K}.
\end{aligned}
\end{equation}
Here, $\theta$ is the vector of dimensions to adjust, $\theta^0$ gives the original design values, and $\Theta$ specifies the allowable adjustment range. For each affected function $k\in\mathcal{K}$, the functional requirements and measurements determine the constraint coefficient vector $w_k$ and bound $b_k$. The parameter $m$ sets the margin.

\section{Experiments and results}\label{sec:experiments}
We first describe the functional assets built by \framework (\cref{sec:dataset}), then compare \framework with coding agents and articulated-asset generators (\cref{sec:main_results}), and finally show that the accepted assets support embodied tasks that require device logic (\cref{sec:tinker}).

\subsection{Dataset}\label{sec:dataset}
We use \framework to build 200 functional assets across 33 device types. They cover cooking and beverage preparation, cleaning and laundry care, storage, security, lighting, and office use. Examples include ovens, washing machines, refrigerators, and smart locks. We build each asset from the appliance's user manual and product images. The asset includes the appliance's geometry, physical structure, and interfaces for assembly and interaction. It also includes a \bdl program, its bindings, and the requirements used to build the asset. On average, each asset has 8.1 joints and 14.8 operable controls, including buttons, knobs, doors, and lids. Of the 200 assets, 78\% have detachable parts. Across the dataset, we count 596 detachable parts and 978 part--mounting position combinations. Some parts can be installed in more than one position.

Control logic is specified by \bdl programs, which contain an average of 89.1 rules and 6.6 timers per asset. These rules cover mode selection and parameter adjustment, assembly dependencies, safety interlocks, scheduled starts and stage transitions, pausing and resuming operation, and short presses, long presses, and button combinations. The programs also include protection logic for boil-dry conditions, overheating, overloads, and jams, and provide operating status, completion notifications, and fault alerts through displays, indicator lights, and sound.

\subsection{Main Results}\label{sec:main_results}
\paragraph{Baselines.}
We compare \framework with two groups of methods on 25 appliances from RealAppliance~\cite{gao2025realappliance}. Articulate-Anything~\cite{le2025articulate}, Articraft~\cite{zhou2026articraft}, and Artisan~\cite{cai2026artisan} use coding agents to generate articulated assets with each method's prescribed inputs and pipelines. Their assets contain geometry and joints but no device logic, so we do not evaluate them on function metrics. A generic coding agent receives the same product images and manuals as \framework and builds a complete asset in its own coding environment for the same objective, implementing device logic as a free-form Python controller. We evaluate the coding agent and \framework with GPT-6 Astra~\cite{openai_gpt6_astra} and GPT-6.1 Sol~\cite{openai_gpt61_sol}, matching budget limits and reasoning settings within each base model. The three articulated-asset generators use GPT-6 Astra.

\begin{figure*}[t]
\centering
\includegraphics[width=\textwidth]{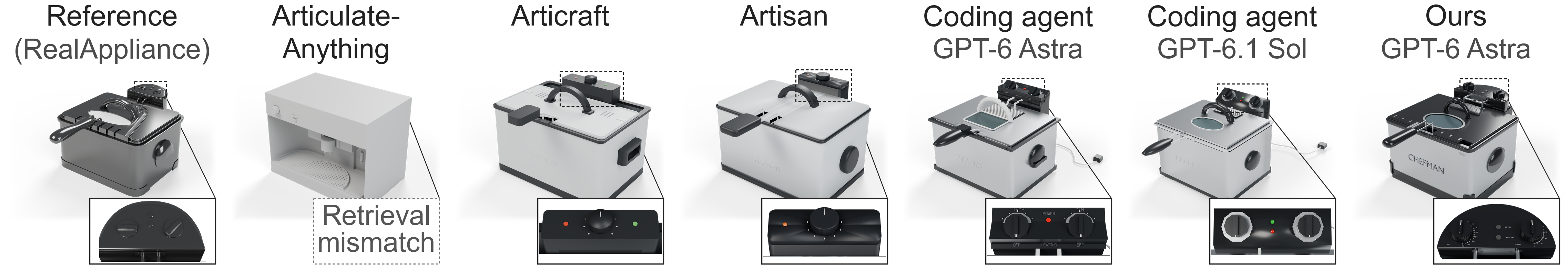}
\caption{\textbf{Qualitative comparison at global and local scales.} Full-object views show the overall shape of the deep fryer, while enlarged control-panel views reveal differences in component geometry, layout, and surface detail.}
\label{fig:qualitative}
\end{figure*}

\paragraph{Evaluation protocol.}
We operate generated assets in simulation to assess whether they perform the functions specified in their manuals. Human annotators, assisted by an LLM, extract test conditions from RealAppliance operation tasks and functional rules in the manuals. Each test specifies an initial configuration, an operation sequence, and the expected device states, display outputs, and physical effects at each step. Tests cover normal use, changes in operating conditions, and accessory assembly and disassembly.

To execute these tests on assets with different structures and names, we establish an interface mapping after delivery. Human annotators and an independent model inspect the asset structure and control program to map the controls and parts named in the tests to actual joints, touch surfaces, or rigid bodies. They also align the names and values of device states and outputs. The evaluator uses these mappings, asset declarations, and scene geometry to determine part motion ranges and accessory installation poses, allowing the same operation specifications to be executed across assets.

The evaluator sets the initial configuration and executes the operation sequence in Isaac Sim. The asset’s control program senses these operations and responds. After each operation, the evaluator reads device states and display outputs and measures the motion of relevant parts for scoring.

\paragraph{Evaluation metrics.}
We assess complete functions, operation interfaces, and physical behavior. Our primary metric, the \emph{executable function rate} (EFR), measures the fraction of specified functions that the asset fully implements. A function passes only if all its tests satisfy their logical and physical requirements and its required interfaces are usable. To examine the device's responses to operations, the \emph{logic pass rate} (Logic pass) measures the fraction of tests with logical criteria in which device states, indicator lights, and display outputs all match expectations. \emph{Pair correctness} (Pair corr.) evaluates interlocks using paired tests of the same operation with its prerequisite satisfied and unsatisfied. A pair is correct only if the permitted-operation and refusal tests pass.

Interface metrics assess the structural support for operations and whether they succeed. \emph{Interface coverage} (Coverage) measures the fraction of required interfaces that have an appropriate operating structure and pass geometric checks along their operation paths where applicable. The \emph{interface success rate} (ISR) measures the fraction of all required interfaces that pass interaction checks in simulation.

Physical metrics assess whether usage configurations can be maintained and whether motion causes geometric interference. The \emph{hold rate} (Hold) considers distinct initial configurations that should be maintained passively. It measures the fraction in which the scene settles and all specified parts retain their required states after the parts are released. The \emph{collision rate} (Collision) scans each joint's range of motion separately and reports the fraction of sampled poses in which at least one pair of parts penetrates more than 1\,mm deeper than in the delivered pose.

\paragraph{Results.}
With GPT-6 Astra and the same inputs, \framework achieves an EFR of 81.5\%, compared with 49.9\% for the coding agent (\cref{tab:asset_function_results}). The coding agent can generate control programs from manuals and implement some complete functions, but device behavior also depends on the relationships among operating conditions, assembly states, and control responses. Interlock tests capture this difference: \framework achieves a pair correctness of 81.6\%, compared with 47.2\% for the coding agent. The gap in functional performance thus extends to whether a device continues to respond correctly when operating conditions change.

Articulated-asset generators primarily construct geometry and joints. Their outputs contain no device logic and omit some controls and accessories required for device functions. The coding agent accounts for functional requirements when constructing both the physical structure and control program, covering more of the required interfaces. Its coverage reaches 91.2\%, close to \framework's 95.1\%. However, some control operations and accessory assembly or disassembly operations still fail in simulation, with an ISR of 68.9\%, compared with 85.9\% for \framework. These results suggest that accounting for functional requirements improves interface completeness, while successful interaction still requires appropriate interface design.

Physical checks reveal that generated parts may fail to maintain the configurations required for use. For example, the lever in one Artisan toaster asset moves downward after release, leaving the device outside the configuration required for subsequent operations. \framework achieves a hold rate of 93.3\%, compared with 81.0\% for the coding agent and at most 42.8\% for the articulated-asset generators. Motion scans also reveal buttons entering their casings and doors rotating into the appliance body. Although the joints permit motion, the surrounding geometry can obstruct it.

\subsection{Functional Reasoning and Execution in \benchmarkname}\label{sec:tinker}
\begin{table*}[t]
\centering\small
\caption{\textbf{Trace-based scoring and model results on \benchmarkname.}
(a) Both scoring methods use the same 820 G/R executions. The endpoint check retains explicit submission, object release, and final-window requirements.
(b) Each condition covers 205 tasks per model. PairAcc and TSR average device-level rates across 30 appliances.}
\label{tab:diagnostic_main_results}
\noindent\textbf{(a) Endpoint check and task success}\par\smallskip
\begin{tabularx}{\linewidth}{@{}*{3}{>{\centering\arraybackslash}X}@{}}
\toprule
Endpoint pass & Task success & Endpoint pass, task failure \\
\midrule
572/820 (69.8\%) & 424/820 (51.7\%) & \textbf{148/572 (25.9\%)} \\
\bottomrule
\end{tabularx}
\par\medskip
\noindent\textbf{(b) Paired prediction and execution}\par\smallskip
\setlength{\tabcolsep}{3pt}
\begin{tabularx}{\linewidth}{@{}l*{7}{>{\centering\arraybackslash}X}@{}}
\toprule
 & \multicolumn{2}{c}{PairAcc $\uparrow$} & \multicolumn{3}{c}{TSR $\uparrow$}
 & \multicolumn{2}{c}{Fail if correct $\downarrow$} \\
\cmidrule(lr){2-3}\cmidrule(lr){4-6}\cmidrule(lr){7-8}
Model & G & R & G & R & RP & G & R \\
\midrule
GPT-6 Astra & 81.3\% & 90.3\% & 54.0\% & 70.3\% & 72.0\% & 42.6\% & 25.9\% \\
GPT-6 Sol & 66.3\% & 86.0\% & 25.0\% & 41.0\% & 51.0\% & 65.0\% & 53.1\% \\
\bottomrule
\end{tabularx}
\end{table*}

\begin{figure}[t]
\centering
\includegraphics[width=\columnwidth]{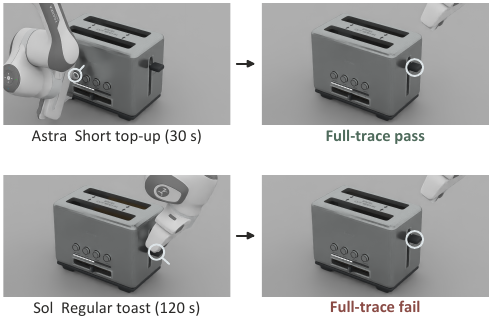}
\caption{Both runs pass the endpoint check after correct predictions, but only Astra starts the requested short cycle; Sol starts a regular one. Images show reenactments.}
\label{fig:tinker_example}
\end{figure}

\benchmarkname uses validated \framework assets to evaluate whether an agent can predict the consequence of an action and produce the intended outcome on the same device. Unlike benchmarks that check the resulting state of the target joint~\cite{long2025checkmanual} or interact through a state-machine simulator~\cite{zheng2026vgebench}, \benchmarkname scores executions using recorded device states and physical motion, covering stage order, task constraints, and the specified physical effects. For each task, we pair predictions of the appliance's response with an execution on the same asset. The paired results show how often execution fails when both answers are correct. \Cref{fig:tinker_example} compares two executions of the same toaster task under endpoint and full-trace scoring.

\paragraph{Evaluation protocol.}
\benchmarkname contains 205 tasks across 30 appliances. For each execution task, we select one device rule needed for the task and design two prediction questions around it. The questions use the same action, ask about the same outcome, and offer the same answer choices. We vary one prerequisite and run the appliance's behavior program in both cases to verify that the correct answer changes. In execution, the agent receives RGB observations and operates the appliance through a force-limited manipulation interface in Isaac Sim~\cite{isaacsim}. Each task has a fixed step budget.

In G, the execution agent receives the task goal, and the prediction agent receives the initial condition, action, and answer options. R adds the same device-specific rule excerpt to both evaluations. For execution, RP adds part location hints to R. At each step, the agent receives the names and normalized image coordinates of parts the simulator can localize in the current view.

Pair accuracy (PairAcc) is the fraction of prediction pairs for which both answers are correct. Task success rate (TSR) is the fraction of successful executions. To succeed, an execution must achieve the goal and complete the required stages in order. It must also respect task prohibitions and pass all required timing and physical checks. For G and R, we match prediction pairs to executions by model, task, and information condition. Among pairs with both answers correct, we report the fraction whose matched execution fails.

\paragraph{Trace-based scoring detects process failures.}
GPT-6 Astra~\cite{openai_gpt6_astra} and GPT-6 Sol~\cite{openai_gpt6_sol} each attempted all 205 tasks once in G and once in R, yielding 820 executions. We scored these same runs twice, once using endpoint checks and once using the full execution trace~\cite{li2024embodied}. Of the 572 runs that passed the endpoint checks, 148 (25.9\%) failed full-trace scoring because they missed a required stage or performed a prohibited action (\cref{tab:diagnostic_main_results}(a)). For example, Sol ran a regular toast cycle in a task that called for a short top-up. The carriage rose before submission, so the run passed the endpoint check. The recorded device states showed that the requested short top-up cycle never started.

\paragraph{Correct predictions can accompany failed executions.}
We paired predictions and executions task by task for each model and G/R condition. Of the 676 prediction pairs with both answers correct, 308 (45.6\%) corresponded to failed executions. These failures spanned 155 tasks. In the toaster example above, Sol answered both questions about the short top-up rule correctly under G. In the execution, it started a regular toast cycle. Each prediction pair tests a single device rule, and success in execution requires completing all stages of the task and satisfying its constraints.

PairAcc and TSR were higher in R than in G for both models. TSR was also higher in RP than in R for both models, with a larger gain for Sol (\cref{tab:diagnostic_main_results}(b)).

\section{Conclusion}\label{sec:conclusion}
We presented \framework, a framework that automatically generates functional 3D appliances from user manuals and product images. It jointly constructs geometry, assembly connections, and control programs, using independent functional tests to guide repairs. We built 200 functional assets spanning 33 device types. On appliances from RealAppliance, \framework achieves a substantially higher executable function rate than the baselines. Evaluation on \benchmarkname shows that agents can predict device behavior correctly yet fail the task, and can declare it complete without noticing a skipped step or a violated constraint.
\section*{LLM Usage Statement}
We used large language models through APIs for functional asset construction and agent evaluation, with the models reported in \cref{sec:main_results,sec:tinker}. Our construction pipeline used GPT-6 Astra and GPT-6.1 Sol. In the benchmark experiments, we used GPT-6 Astra and GPT-6 Sol as high-level controllers for robot interaction.

In addition, we used coding and writing tools based on large language models (OpenAI Codex and Claude Code) to translate text, to implement data processing, and evaluation code, and to build and organize datasets. We did not use generative AI to formulate research questions, design methods or experiments, or interpret results. We also used these tools to draft and polish parts of the text and to write rendering scripts for figures.

We have reviewed all AI-assisted work: every number reported in the paper was checked against the experimental result files, and every reference was checked against its original source. We take responsibility for the final content of this work, including text, claims, and artifacts produced with the aid of generative AI.

{
    \small
    \bibliographystyle{ieeenat_fullname}
    \bibliography{main}
}

\clearpage
\setcounter{page}{1}
\setcounter{table}{0}
\setcounter{figure}{0}
\renewcommand{\thetable}{S\arabic{table}}
\renewcommand{\thefigure}{S\arabic{figure}}
\twocolumn[{%
\centering
{\Large\textbf{\thetitle}\par}
\vspace{0.5em}
{\Large Supplementary Material\par}
\vspace{1.0em}
\captionsetup{type=table}
\centering\small
\setlength{\tabcolsep}{3pt}
\caption{\textbf{Ablation of the construction process} with GPT-6 Astra on the 25 devices of \cref{tab:asset_function_results}. Each variant removes one component of \framework from both construction and acceptance. The metrics follow \cref{tab:asset_function_results}.}
\label{tab:harness_ablation}
\begin{tabular*}{\textwidth}{@{\extracolsep{\fill}}l*{7}{c}@{}}
\toprule
 & \multicolumn{3}{c}{Function} & \multicolumn{2}{c}{Interfaces} & \multicolumn{2}{c}{Physics} \\
\cmidrule(lr){2-4}\cmidrule(lr){5-6}\cmidrule(l){7-8}
Variant & \shortstack{Logic\\pass $\uparrow$} & EFR $\uparrow$ & \shortstack{Pair\\corr. $\uparrow$} & Coverage $\uparrow$ & ISR $\uparrow$ & Hold $\uparrow$ & Collision $\downarrow$ \\
\midrule
\framework & \textbf{84.2} & \textbf{81.5} & \textbf{81.6} & \textbf{95.1} & \textbf{85.9} & \textbf{93.3} & \textbf{1.2} \\
\midrule
w/o verification during use & 82.0 & 78.8 & 72.6 & 92.8 & 82.7 & 89.4 & 2.9 \\
w/o physical checks & 37.9 & 36.6 & 33.9 & 72.4 & 38.9 & 49.0 & 20.0 \\
\bottomrule
\end{tabular*}

\vspace{1.5em}
}]
\appendix

\section{Ablation of the Construction Process}\label{sec:ablation}
\begin{figure*}[t]
\centering
\includegraphics[width=\textwidth]{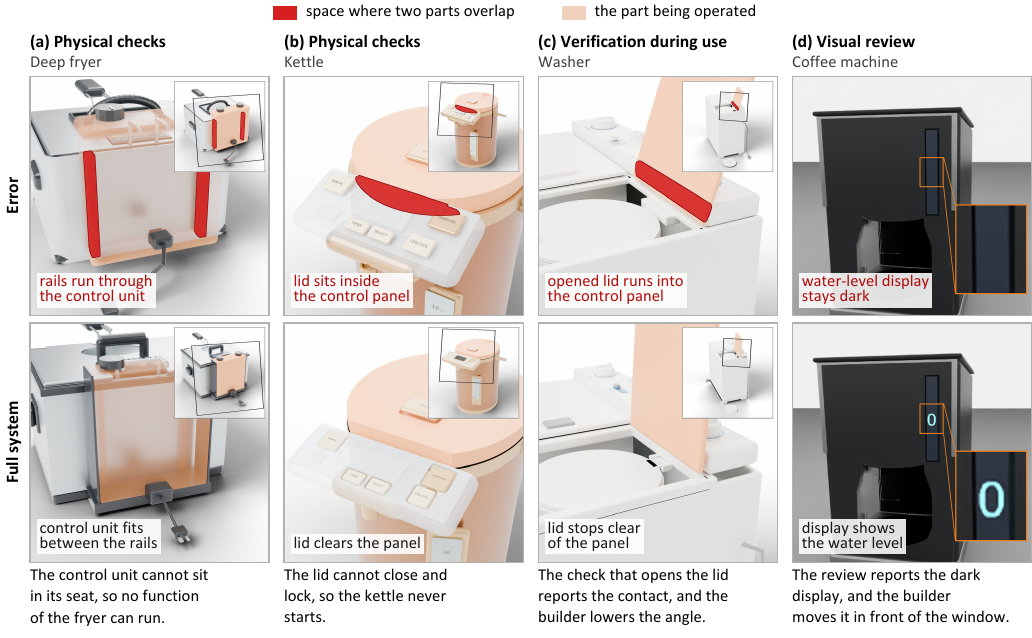}
\caption{\textbf{Errors that the checks remove.} The top row shows the error, and the bottom row shows the asset of the full system for the same device in the same state. Red marks space where two parts overlap, and orange marks the part being operated. (a, b) Without physical checks, the control unit of a deep fryer does not fit between its rails, and the lid of a kettle sits inside the control panel. (c) Without verification during use, the spin-dryer lid of a twin-tub washer runs into the control panel when it is opened. (d) In a draft that the visual review rejected, the water-level display of a coffee machine lies behind its window and stays dark.}
\label{fig:ablation_cases}
\end{figure*}

We ablate the construction process on the 25 devices of \cref{tab:asset_function_results} (\cref{tab:harness_ablation}). Each variant removes one component from both construction and acceptance and keeps the base model (GPT-6 Astra), specification, functional tests, and budget of the full system. The full system runs the physical checks on the delivered pose and in every state that the tests reach. The variant without verification during use runs them only on the delivered pose, and the variant without physical checks does not run them in any state. Every device is built once and scored as in \cref{sec:main_results}. \cref{fig:ablation_cases} shows typical errors next to the asset of the full system in the same state.

\paragraph{Physical checks.} Removing the physical checks has the largest effect. The EFR falls from 81.5\% to 36.6\% and the hold rate from 93.3\% to 49.0\%, and the collision rate rises from 1.2\% to 20.0\%. The builder writes geometry, joints, and assembly relations from the manual and the product images without seeing the asset move, and without these checks nothing tests whether its parts fit together. For example, the control unit of a deep fryer is wider than the gap between the rails that hold it and cannot sit in its seat, so none of the functions of the fryer can run (\cref{fig:ablation_cases}a). In another asset, the lid of a kettle is modeled inside the control panel, so it cannot close and lock, and the kettle never starts (\cref{fig:ablation_cases}b).

\paragraph{Verification during use.} When only the delivered pose is checked, pair correctness falls from 81.6\% to 72.6\%, the EFR from 81.5\% to 78.8\%, and the hold rate from 93.3\% to 89.4\%, while the collision rate rises from 1.2\% to 2.9\%. Some conflicts arise only when the device is operated. For example, a lid that clears the cabinet when closed can swing into the control panel as it opens. \framework therefore drives the asset through the states that its tests reach, such as opened lids and doors, inserted accessories, and turned controls, and checks each of them. When the full system builds the twin-tub washer of \cref{fig:ablation_cases}c, the check that opens the spin-dryer lid reports that the lid runs into the control panel, and the builder lowers the opening angle so that the lid stops clear of it. The variant without verification during use never checks the washer with this lid open, and the lid of the washer that it delivers runs into the control panel when it is opened.

\paragraph{Visual review.} The visual review keeps the appearance of the asset consistent with the product and makes sure that what the device shows can be seen. In this review, an independent vision model compares renderings of the asset, in the states that its tests reach, with the product images and with what each state should show, such as a lit indicator or a reading on the display. The tests read the outputs that the program reports, so a light or display that the program sets correctly but that cannot be seen passes them. For example, in a draft of a coffee machine, the water-level display lies behind its window and stays dark. The review reports it, and the builder moves the display forward (\cref{fig:ablation_cases}d).

\section{Setup of the Asset Experiments}
\paragraph{Inputs.} The coding agent reads the text of the manual and can view its figures, every manual page as an image, and the product images, and its task asks it to build an operable simulation asset of the device described in these materials. Neither the coding agent nor \framework receives functional requirements, interface lists, the names that the tests use, or the tests themselves, and both work in an isolated workspace that contains nothing from the evaluation. \framework derives its requirements, operable parts, and tests from the same material (\cref{sec:spec}), and the modeling code that it writes runs in a sandbox without network access. Articulate-Anything and Articraft receive the product name and the front product image, and Artisan receives the product name with the front and left product images, as their pipelines prescribe.

\paragraph{Budgets and tools.} Within each base model, the coding agent and \framework share inference settings and limits. Each device is limited to ten million tokens, in which cached input counts one tenth, three hours of execution time, five submissions, and 160 model calls. The coding agent writes the geometry and physics layers in OpenUSD and a device program in Python that reads joint and rigid-body states from the simulation and issues commands to it. It can edit its files, view the images, open its USD layers with standard OpenUSD, and run its own Python files, and it decides on its own when to submit. Artisan has the same token and time limits, and Articulate-Anything and Articraft use their default settings. Each method delivers the last candidate that the evaluator can load, and \cref{tab:asset_cost} reports the cost of each method. With GPT-6 Astra, an asset of \framework costs \$8.20, close to the \$6.40 of Artisan, while \framework also builds and verifies the device logic.
\begin{table}[t]
\centering\small
\caption{\textbf{Cost of generation} on the devices of \cref{tab:asset_function_results}, per asset. We report the price of the model calls in US dollars at the list prices of the API and the time in minutes.}
\label{tab:asset_cost}
\begin{tabular}{@{}lcc@{}}
\toprule
Method & Cost (\$) & Time \\
\midrule
Articulate-Anything~\cite{le2025articulate} (GPT-6 Astra) & 0.76 & 2 \\
Articraft~\cite{zhou2026articraft} (GPT-6 Astra) & 0.93 & 5 \\
Artisan~\cite{cai2026artisan} (GPT-6 Astra) & 6.40 & 40 \\
Coding agent (GPT-6 Astra) & 3.51 & 17 \\
Coding agent (GPT-6.1 Sol) & 0.73 & 17 \\
\midrule
Ours (GPT-6 Astra) & 8.20 & 68 \\
Ours (GPT-6.1 Sol) & 1.44 & 79 \\
\bottomrule
\end{tabular}
\end{table}

\paragraph{Tests and scoring.} The tests, functions, and interfaces of each device are derived from its manual and the RealAppliance operation tasks. They are fixed before any asset is generated and are the same for every method. Every metric of \cref{sec:main_results} is computed for each device and then averaged over the devices. Since the tests are fixed first, their names for parts, states, and outputs differ from the names that each method uses in its asset. The interface mapping (\cref{sec:main_results}) matches the two sets of names before the tests run on an asset. A model proposes the mapping. It uses the same prompt for every method, sees neither the steps nor the expectations of the tests, and matches names by meaning. Each mapping is then reviewed against the asset under the same rules for every method. A name in the tests that has no counterpart in the asset means that the asset lacks the interface, and the tests that use it fail.

\paragraph{Operating an interface.} For the interface success rate, every interface is operated in simulation. A button is pressed and must be read as pressed. A dial, door, or lid is moved to each of its positions and back. An accessory is taken out and put back and must rest on its seat. A drive must move its part when the program runs it, and a lock must hold when pulled and release once it is unlocked. Interface coverage is decided from structure and geometry alone. The asset must provide a part of the right kind, such as a pressable joint for a button or a separate part for an accessory, and this part must be able to travel its operating path without passing through other parts.

\section{Details of \benchmarkname}\label{sec:supp_tinker}

\paragraph{Task construction.}
We verify that each execution task can be completed by replaying a reference solution through the same simulation interface used by the models.

\paragraph{Interaction.}
At each step, the model receives the goal, the action interface, its previous actions and notes, and any contact or motion feedback from those actions. The images show the initial and current views, the view before the most recent action when available, and up to two intermediate frames from that action if it was a manipulation action. The first step uses only the initial image. The simulator pauses while the model decides. Each action request counts toward the step budget of the task.

The model returns one structured action per step. The force-limited manipulation interface lets it press a surface, grasp a point, translate or rotate a held part, and release it. During a grasp, the interface supports the part's weight and respects hinge and slider constraints. The model can also change the camera view, observe, wait, fast-forward, or submit with \texttt{finish}. Press and grasp targets use normalized image coordinates, with $(0,0)$ at the upper left and $(1,1)$ at the lower right. Translation and rotation use axes fixed to the tabletop.

\paragraph{Judging.}
To succeed, the model must also release its grasp and submit within the step budget. Isaac Sim advances for 1.5\,s after submission before the judge evaluates the recorded device states and physical measurements.

\paragraph{Prediction forms.}
The prediction questions for each appliance are split into two forms, with one question from each pair on each form. The forms are answered in independent sessions and are the same in G and R.

\begin{figure*}[p]
\centering
\includegraphics[width=\textwidth]{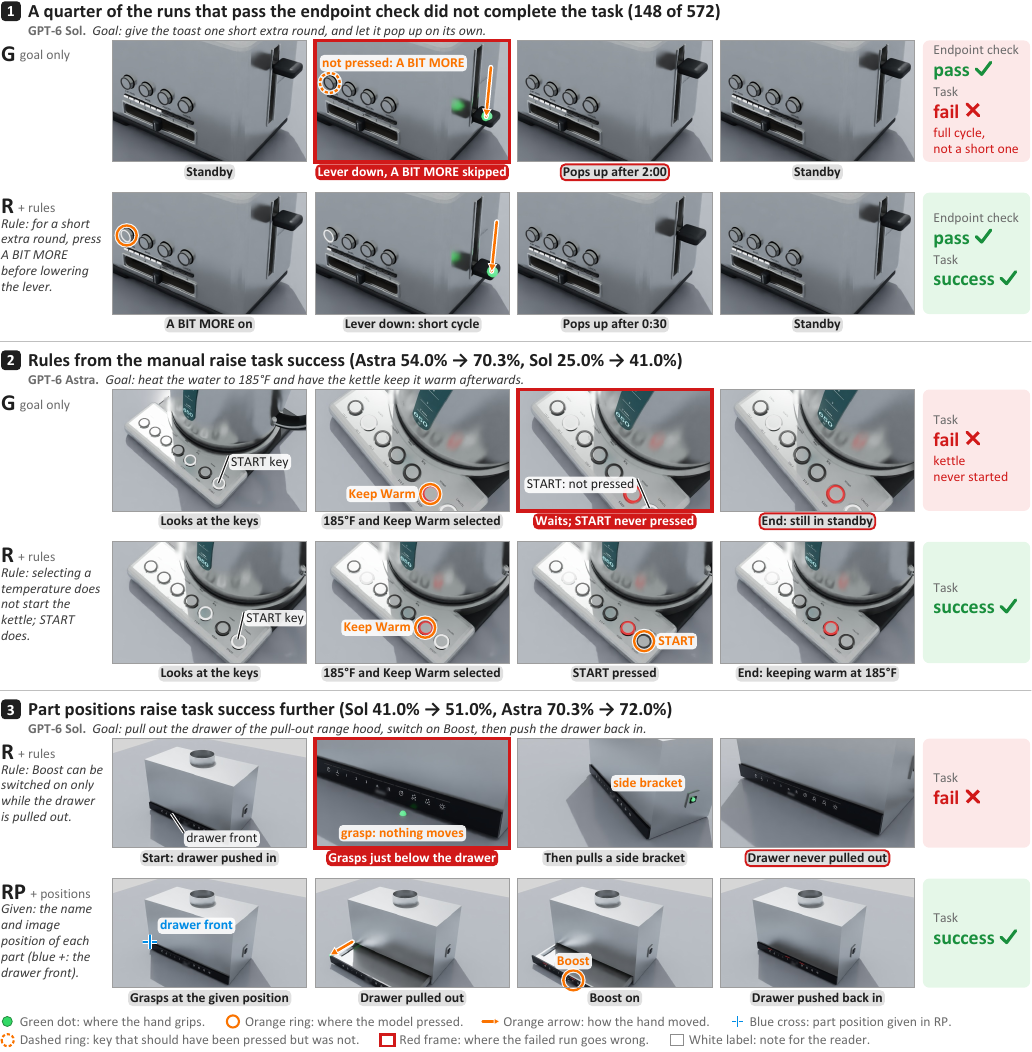}
\caption{\textbf{Recorded runs in \benchmarkname}, one example for each of three findings of \cref{sec:tinker}. Each panel shows the same model on the same task from the same start under two conditions. The red frame marks where the failed run goes wrong, and some frames are close-ups that the model requested. (1)~Under G, GPT-6 Sol lowers the lever without pressing A BIT MORE, so a full two-minute cycle runs. The toaster still pops up and returns to standby, so the endpoint check passes although the task failed. (2)~Under G, GPT-6 Astra selects 185\textdegree F and Keep Warm and then waits. It never presses START, so the kettle stays in standby. Given the rule that selecting a temperature does not start the kettle, it presses START. (3)~Under R, GPT-6 Sol cannot locate the drawer of a pull-out range hood, whose front is the control strip. Its grasp lands just below the strip, nothing moves, and it then pulls a bracket on the side, so the drawer never comes out. Given the position of each part, it grasps the drawer front and pulls the drawer out.}
\label{fig:tinker_episodes}
\end{figure*}

\paragraph{Examples.}
\cref{fig:tinker_episodes} gives one recorded example for each of three findings of \cref{sec:tinker}, namely runs that pass the endpoint check without completing the task, the gain from the rules of the manual, and the further gain from part positions.

\section{Released Assets}\label{sec:supp_gallery}
\begin{figure*}[p]
\centering
\includegraphics[width=0.86\textwidth]{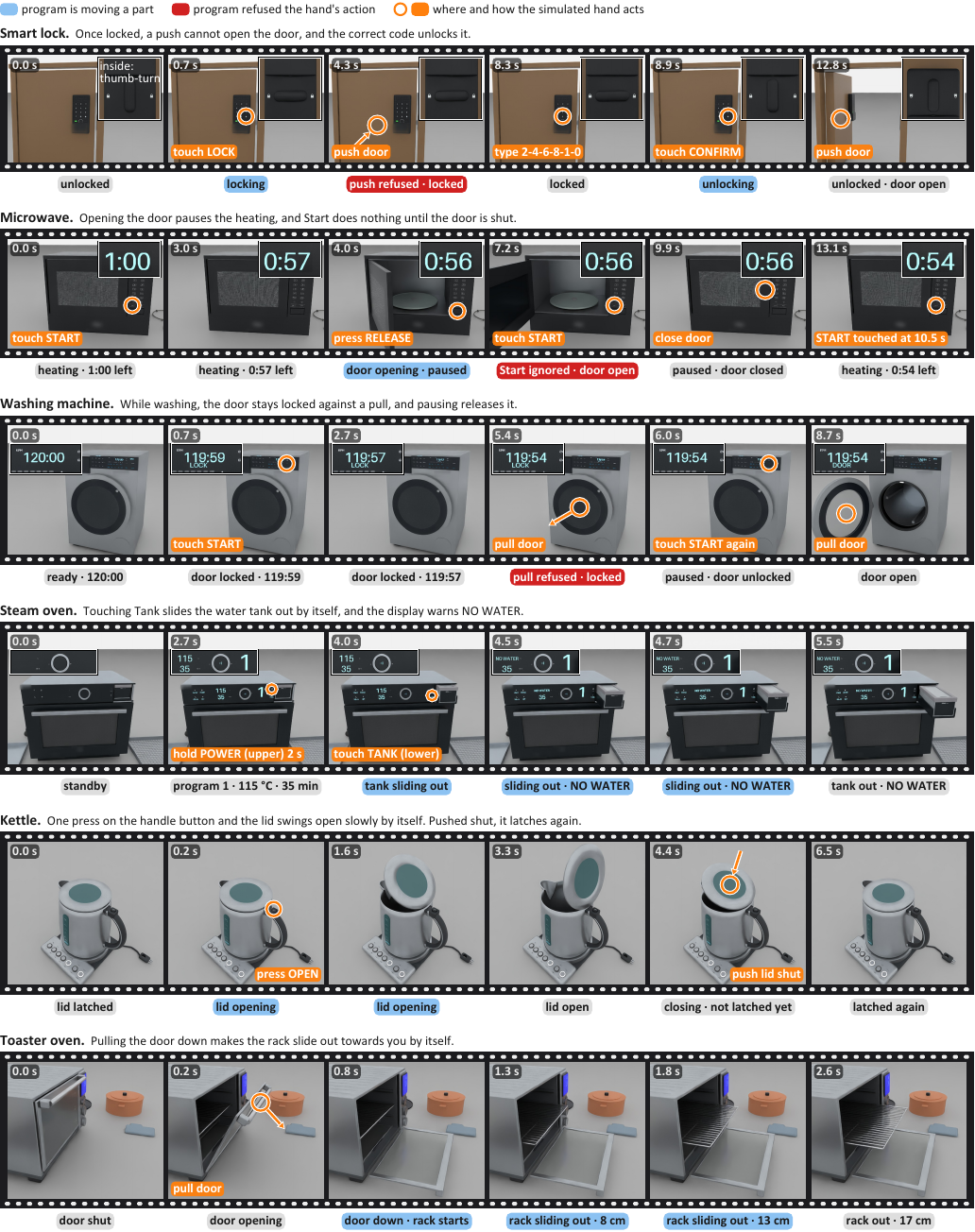}
\caption{\textbf{Released assets executing their functions} in the physics simulator. Each strip is one continuous run of one asset seen from a fixed camera, with the simulation time since its first frame. Orange rings, arrows, and tags show where and how the simulated hand acts. Apart from the doors and the lid that it pushes, pulls, or closes, every motion, light, and readout comes from the program of the asset. The label under each frame is the state of the program at that moment. Blue marks a part that the program is moving, and red marks an action of the hand that the program refused. In the first three rows the program refuses an action. The locked front door stays shut when pushed, the microwave ignores Start while its door is open, and the washer keeps its door locked while it washes. In the last three rows the program moves a part by itself. The water tank of the steam oven slides out, the lid of the kettle swings open, and the rack of the toaster oven slides out once the door is down. Insets in the first four rows are close-ups of the display or, for the lock, of the inside of the door.}
\label{fig:asset_functions}
\end{figure*}

\begin{figure*}[p]
\centering
\includegraphics[width=\textwidth]{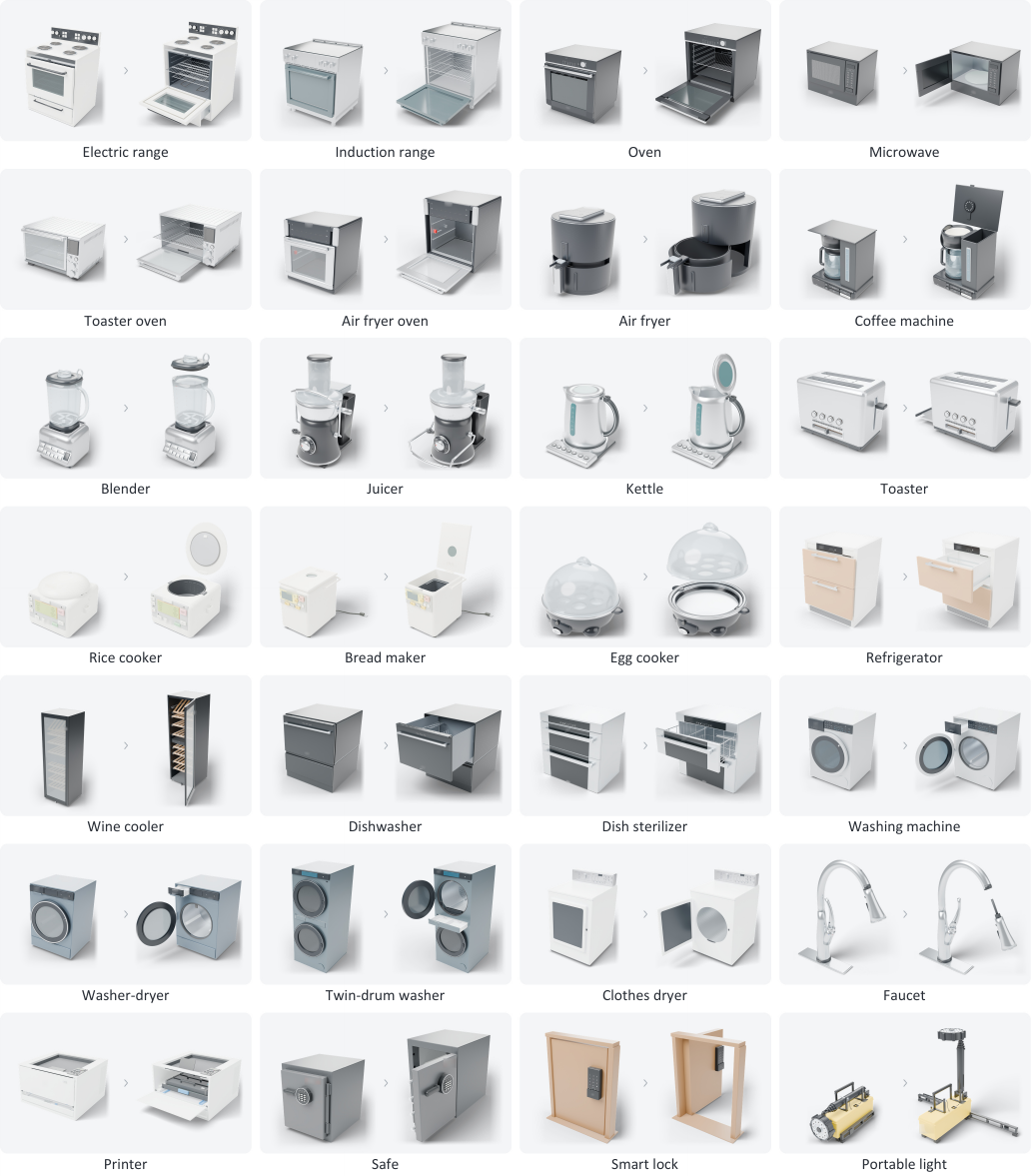}
\caption{\textbf{Released assets.} Each cell shows one asset as delivered (left) and with its doors, lids, drawers, and removable parts opened or taken out (right).}
\label{fig:asset_gallery}
\end{figure*}

\cref{fig:asset_functions} shows six of the assets of \cref{sec:dataset} executing functions from their manuals in simulation. A simulated hand operates each asset, and the program of the asset responds. It updates the display, moves the parts that the device drives itself, and keeps a door locked or ignores a control while the condition for it is not met. \cref{fig:asset_gallery} shows 28 of the assets, each as delivered and with its parts opened.

\section{Qualitative Comparison}\label{sec:supp_comparison}
\begin{figure*}[t]
\centering
\includegraphics[width=\textwidth]{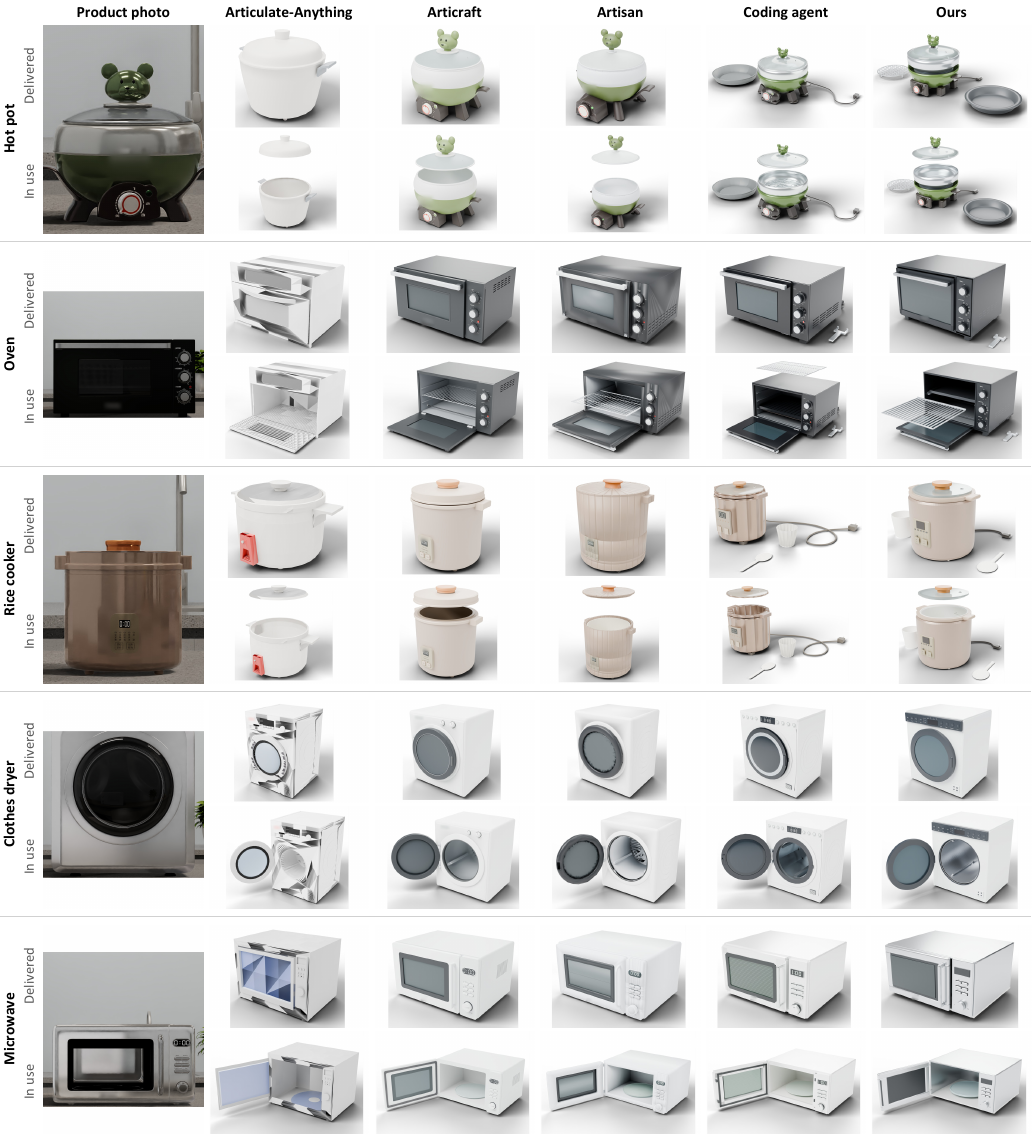}
\caption{\textbf{Qualitative comparison} on five of the 25 devices of \cref{tab:asset_function_results}. For each device, the top row shows the asset as delivered and the bottom row shows it in use, with doors, lids, and drawers opened and removable parts taken out. The product photo is the front image given to the methods. The coding agent and Ours use GPT-6 Astra.}
\label{fig:comparison}
\end{figure*}

\cref{fig:comparison} shows the assets of all methods for five of the 25 devices of \cref{tab:asset_function_results}, as delivered and in use. Articulate-Anything retrieves an existing object, which is often a different device and lacks the controls and parts that the functions of the device need. The assets of Articraft and Artisan have the shape of the device and a door or lid that opens, but the parts that the device is used with are absent or cannot be taken out. For example, the hot pot has no steaming rack, and the rack of the oven stays inside it. The coding agent and \framework build these parts as separate objects, such as the steaming rack of the hot pot, the measuring cup of the rice cooker, and the rack of the oven, so the steps of the manual that handle them have something to act on.

\end{document}